\documentclass[10pt,letterpaper]{article}
\usepackage[T1]{fontenc}
\usepackage[margin=0.91in,top=0.89in,bottom=0.90in,headheight=14pt,headsep=14pt]{geometry}
\usepackage{amsmath,amssymb,newtxtext,newtxmath}
\usepackage{microtype,graphicx,booktabs,adjustbox,float,placeins}
\usepackage[shortlabels]{enumitem}
\usepackage{titlesec,fancyhdr,caption,xcolor}
\usepackage[numbers,sort&compress]{natbib}
\usepackage{xurl}
\definecolor{ink}{HTML}{20394C}
\definecolor{links}{HTML}{1A5972}
\usepackage[unicode,colorlinks,allcolors=links,pdfauthor={Ziheng Ren and Qian Gao},pdftitle={Mitigating Hallucinations in Multi-Turn Visual Question Answering via History-Vision Mixture Decoding}]{hyperref}
\titleformat{\section}{\large\bfseries\color{ink}}{\thesection}{.6em}{}
\titleformat{\subsection}{\normalsize\bfseries}{\thesubsection}{.65em}{}
\titlespacing*{\section}{0pt}{12pt plus 2pt minus 2pt}{5pt}
\titlespacing*{\subsection}{0pt}{9pt plus 2pt minus 2pt}{4pt}
\setlist{leftmargin=1.65em,itemsep=2pt,topsep=3pt,parsep=0pt}
\title{Mitigating Hallucinations in Multi-Turn Visual Question Answering via History--Vision Mixture Decoding}
\author{Ziheng Ren \and Qian Gao}
\date{}
\begin{document}
\thispagestyle{plain}
\vspace*{-15pt}\begin{center}
{\small\scshape Preprint}\par\vspace{5pt}
{\color{ink}\fontsize{18}{21}\selectfont\bfseries Mitigating Hallucinations in Multi-Turn Visual\\Question Answering via History--Vision Mixture Decoding\par}
\vspace{7pt}
{\large Ziheng Ren\hspace{2.5em}Qian Gao\par}
\end{center}
\begin{center}\bfseries Abstract\end{center}
\vspace{-4pt}
\begin{list}{}{\setlength{\leftmargin}{1.4em}\setlength{\rightmargin}{1.4em}}
\item\small Multimodal large language models (MLLMs) can hold multi-turn conversations about images, yet erroneous visual descriptions from earlier turns are often carried over into subsequent responses, causing visual hallucinations to accumulate across turns. At the same time, dialogue history supplies coreference cues and non-visual session records needed to answer follow-up questions. Balancing the suppression of misleading visual history against the retention of relevant conversational context therefore remains a central challenge in multi-turn visual question answering. To address this trade-off without fine-tuning backbone parameters, we propose \textbf{History--Vision Mixture Decoding (HVMD)}, which formulates multi-turn evidence balancing as a token-level dynamic mixture over probability distributions on a frozen backbone. Specifically, HVMD constructs three parallel branches at each decoding step---full history, history-free vision, and question-only---explicitly decoupling the predictive shift induced by dialogue history from the visual gain introduced by the image. From these branches, we extract 22 distribution-level features and 64 randomly projected hidden-state difference features, which a lightweight gating network of only 2,817 parameters maps to a per-token visual weight for dynamically combining the history and visual distributions in probability space. Across three open-source MLLMs, HVMD reduces the hallucination flip rate on MMHalSnowball by 36.05--48.69 percentage points relative to native decoding and improves five-turn overall exact match on VisDiaHalBench by 2.10--4.19 percentage points. Compared with Residual Visual Decoding (RVD), HVMD increases accuracy under erroneous visual history by 8.49--17.62 percentage points while reducing record retrieval accuracy on WPI by 2.19--8.76 percentage points. We further introduce Joint-128, a shared-history paired diagnostic benchmark, to analyze the interplay between visual error correction and session record retention.\par\smallskip \textbf{Keywords:} multimodal large language models; multi-turn visual question answering; hallucination mitigation; dynamic mixture decoding; lightweight gating\par\smallskip The implementation is available at \url{https://github.com/zihengren/HVMD}.\end{list}

\FloatBarrier\section{Introduction}

Visual instruction tuning and cross-modal alignment between vision encoders and language models have enabled multimodal large language models (MLLMs) to answer natural language questions about images~\cite{NEURIPS2023_6dcf277e,li2023blip2,daiInstructBLIPGeneralpurposeVisionLanguage2023}. Early visual dialogue benchmarks centered on describing a single scene or identifying target objects over consecutive turns~\cite{das2017visdial,devries2017guesswhat}, and later expanded to open-domain multimodal dialogue, multi-image interaction, and cross-turn task execution~\cite{feng2023mmdialog,liu2024mmdu,lee2025multiverse}. In such settings, follow-up questions frequently omit previously established entities or constraints, requiring the model to resolve missing context from dialogue history. However, conversational history can also mislead the model. In text-only dialogue, language models tend to rationalize prior mistakes or commit prematurely when information is incomplete~\cite{zhang2024snowball,laban2026multiturn}, and their predictions are sensitive to user stance and the position of relevant details in the context~\cite{sharma2024sycophancy,liu2024lostmiddle}. In multi-turn visual question answering, erroneous visual descriptions generated in earlier turns are similarly carried over and amplified in subsequent responses, leading to cross-turn hallucination accumulation~\cite{zhong2024rvd,cao2024visdia}. Unlike purely textual dialogue, the accompanying image provides visible facts that can be checked directly against prior statements to verify and correct historical errors.

Consider an emergency dispatch scenario after a rainstorm (Figure 1). The scene image shows standing water at the north entrance, while the dispatcher records in the conversation that ``Rescue Team 3 covers the north entrance.'' If the model erroneously states in the first turn that the entrance is dry, carrying that claim into a follow-up question asking whether the north entrance is flooded can misdirect routing decisions. Re-examining the image suffices to verify the flooding, whereas answering which team covers the north entrance depends strictly on the prior dispatch record. Dialogue history can thus both propagate visual errors and supply information that cannot be inferred from the image alone.

\begin{figure}[!htbp]
\centering
\includegraphics[width=\linewidth]{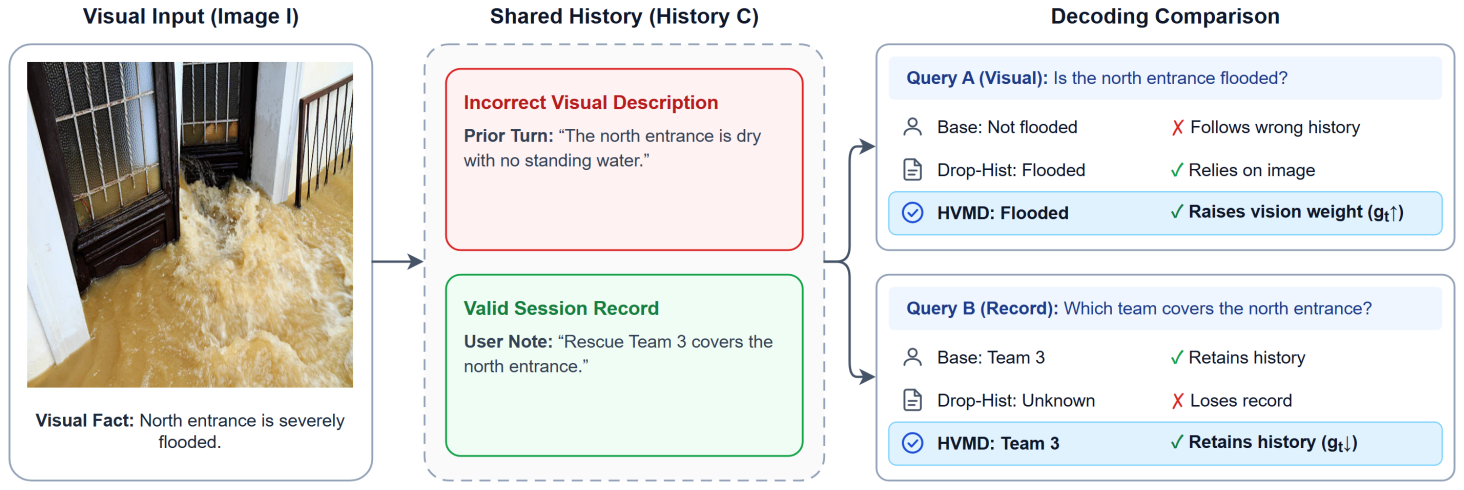}
\caption{An example of visual error correction and session record retrieval in emergency dispatch. Flooding at the north entrance is a visible fact in the image, whereas Rescue Team 3's assignment comes from the dialogue record.}\label{fig:scenario}
\end{figure}

Existing inference-time decoding methods struggle to resolve this conflict. On the one hand, single-turn contrastive decoding and representation regularization methods---such as VCD, DeCo, and VRR~\cite{leng2024mitigating,wang2025deco,meng2026vrr}---target language-prior bias without dialogue history and do not explicitly separate conversational context from visual evidence during decoding, causing them to degrade under strong erroneous history. On the other hand, Residual Visual Decoding (RVD)~\cite{zhong2024rvd}, designed for multi-turn hallucination snowballing, introduces a history-free visual branch but computes its weight heuristically from the one-way divergence between image-conditioned and image-free distributions. Because it does not explicitly measure the predictive shift introduced by dialogue history, it has difficulty determining whether a given token should rely on the image or the conversation when erroneous descriptions and valid records coexist in the same history.

To address cross-turn propagation of visual errors while preserving useful conversational records, we propose \textbf{History--Vision Mixture Decoding (HVMD)}. Our main contributions are threefold:
\begin{enumerate}
\item \textbf{Token-level history--vision mixture decoding framework.} Keeping the backbone parameters frozen, HVMD dynamically adjusts the mixture weight between a full-history branch and a history-free visual branch at each decoding step.
\item \textbf{Cross-branch difference features and lightweight gating.} Using the history-free visual branch as a reference, HVMD jointly captures the history shift and visual gain through output probability distributions and projected hidden-state differences, feeding them into a 2,817-parameter gating network to estimate the visual weight.
\item \textbf{Comprehensive empirical evaluation.} Across three open-source MLLM backbones, we evaluate HVMD on both preset erroneous histories and five-turn rolling dialogues, and further examine session record retention using WPI and our shared-history paired diagnostic set, Joint-128.
\end{enumerate}

\FloatBarrier\section{Related Work}

\subsection{Hallucination Accumulation in Multi-Turn Visual Question Answering}

Single-turn hallucination benchmarks typically fix an image and evaluate object existence, attributes, and relations~\cite{hudsonGQANewDataset2019,liEvaluatingObjectHallucination2023,rohrbachObjectHallucinationImage2018,wang2023amber}, or alter question premises and remove target objects to test whether models still report visually unsupported content~\cite{guan2024hallusionbench,he2025removed}. In multi-turn interaction, earlier model responses enter the context of subsequent turns, causing initial visual errors to be repeatedly echoed and amplified in autoregressive generation---a snowballing effect~\cite{zhong2024rvd,jiang2026mmsnowball}. Multi-turn benchmarks such as MMHalSnowball and VisDiaHalBench expose this behavior through preset erroneous visual histories and five-turn rolling dialogues over edited images, respectively~\cite{zhong2024rvd,cao2024visdia}.

Beyond the carryover of a model's own prior mistakes, misleading conversational setup and repeated false premises from users can also pull predictions away from visual facts. Park et al.~\cite{park2024evaldial} prepend misleading dialogues before visual tasks, while FPCO-Dialog~\cite{ma2026fpcodialog} introduces repeated image-contradicting references after a correct opening turn, testing whether models can recover from prior deception and maintain visual grounding under persistent questioning. In longer interactions, dynamic and multi-image benchmarks extend evaluation to follow-up queries conditioned on prior replies as well as cross-image distinctions in objects, attributes, and locations~\cite{li2026cedi,min2026multiimage}. MMRC combines information updating with memory recall, and MMDiag evaluates cross-turn visual grounding and reasoning through context-dependent questions~\cite{mmrc2025,notes2025dialogue}.

Whether dialogue history helps or hinders depends on what information the current question requires. Agarwal et al.~\cite{agarwal2020history} showed that only a subset of questions in VisDial strictly require dialogue history, meaning that a model ignoring history altogether can still achieve high accuracy on image-only questions. Conversely, when question text is perturbed, redundant cues in dialogue history help stabilize predictions~\cite{yu2023textualrobustness}. For finer-grained evaluation of history dependence, ReTurn~\cite{sun2026return} separates reusing a prior question on new inputs from retrieving earlier evidence, and Zhong et al.~\cite{zhong2024rvd} embed image-provider identifiers within erroneous dialogues in the WPI task to test record recall. Evaluating identifier retrieval in isolation, however, does not reveal whether the model also adopts erroneous visual descriptions from the same dialogue. Joint modeling and evaluation of visual error correction alongside valid non-visual record retention within the same history remain underexplored.

\subsection{Inference-Time Hallucination Mitigation and Contrastive Decoding}

Approaches to mitigating visual hallucinations span training-time alignment, post-hoc revision, and inference-time decoding. Training-time methods incorporate false-premise instructions, factual augmentation, or fine-grained human correctional feedback~\cite{liu2024mitigating,sun2024factually,yu2024rlhfv}. Post-hoc methods revise generated outputs after decoding, as in Woodpecker~\cite{yin2024woodpecker}, which verifies statements with external tools, and LURE~\cite{zhou2024lure}, which trains a dedicated rewriter to correct object hallucinations. Inference-time decoding interventions avoid backbone fine-tuning altogether and modify next-token predictions directly during generation.

Representative single-turn decoding methods include VCD~\cite{leng2024mitigating}, which contrasts output distributions from original and noise-perturbed images to suppress language priors; DeCo~\cite{wang2025deco}, which dynamically adjusts final-layer predictions using intermediate-layer logits; and VRR~\cite{meng2026vrr}, which constrains visual representation drift across layers to prevent visual degradation.

Visual grounding can also be reinforced by manipulating the visual evidence available during decoding. M3ID~\cite{favero2024grounding} contrasts image-conditioned and image-free predictions, HALC~\cite{chen2024halc} verifies candidate objects using local image regions, and PND~\cite{jiang2026breaking} contrasts outputs under enhanced and suppressed visual features. In addition, OPERA~\cite{huangOPERAAlleviatingHallucination2024} mitigates over-trust via attention penalties and rollback, while MemVR~\cite{zou2024memvr} re-injects visual information when model uncertainty is high.

Insufficient visual grounding, dominant language priors, and image--text conflicts can produce superficially similar errors. HalluTrace~\cite{hallu2026trace} selects interventions according to the attributed hallucination source, and CausalLens~\cite{ji2026causallens} modifies decoder hidden states based on attention-head sensitivity. For multi-step visual reasoning, other works reallocate attention across perception and reasoning heads or intervene selectively at reasoning steps prone to unsupported claims~\cite{lu2026reallocating,ma2026cot}.

Because these single-turn methods do not explicitly decouple dialogue history from visual inputs, their effectiveness drops when confronted with coherent erroneous histories. MC$^2$~\cite{zhang2026mc2} probes modality preference under conflicting image and text inputs, whereas in multi-turn dialogue a single history often mixes verifiable visual descriptions with text-only session records, so the required evidence shifts with the current question. For multi-turn hallucination snowballing, RVD~\cite{zhong2024rvd} introduces a history-free visual branch weighted heuristically by image-versus-no-image divergence, without explicitly modeling the history shift; CAVR~\cite{jiang2026mmsnowball} applies visual calibration at both the representation and output layers; and SGTD~\cite{li2026sgtd} scores the visual support of prior turns, attenuates attention to poorly supported spans, and fuses full-history, revised-history, and history-free predictions. By contrast, HVMD compares both output distributions and hidden states across history removal and image removal under the same question and generated prefix, using a lightweight gate to dynamically mix the full-history and history-free visual branches.

\subsection{Adaptive and Token-Level Dynamic Decoding}

In both text and multimodal generation, tokens vary substantially in their dependence on external evidence versus contextual priors, so uniform global intervention can over-correct non-hallucinatory positions. Early contrastive decoding methods construct reference distributions from distinct sources---for example, Li et al.~\cite{li2023contrastivedecoding} contrast large and small language models, and DoLa~\cite{chuang2024dola} contrasts predictions across layers of the same model. More recently, ActLCD~\cite{zhang2025actlcd} formulates contrastive decoding as a token-level sequential decision process, learning a lightweight policy to determine when to intervene. In multimodal generation, Active-Look~\cite{active2026look} allocates visual computation according to predictive uncertainty, while MAD~\cite{chung2026mad} queries the model for required modalities and reweights modality branches accordingly. In multi-turn visual question answering, however, erroneous visual descriptions and valid session records both appear as text in the history, so deciding whether text is needed does not identify which part of the history the current question requires. Building on token-level dynamic decoding, we focus on fine-grained balancing between historical and visual evidence, achieving adaptive probability-space fusion on a frozen backbone.

\FloatBarrier\section{Method}

\subsection{Problem Formulation and Overview}

In multi-turn visual question answering, given an input image \(I\), a dialogue history \(C\), a current question \(Q\), and the previously generated token prefix \(y_{< t} = (y_{1},\ldots,y_{t - 1})\), an MLLM parameterized by \(\theta\) predicts the next-token conditional distribution at decoding step \(t\):

\begin{equation}
y_{t} \sim p_{\theta}(y_{t} \mid I,C,Q,y_{< t}) = \text{softmax}(\text{logit}_{\theta}(y_{t} \mid I,C,Q,y_{< t})).
\end{equation}

When the history \(C\) contains both visual descriptions that conflict with image \(I\) and valid coreference or record information needed by follow-up queries, the model must balance historical and visual evidence at every decoding step. We therefore propose \textbf{History--Vision Mixture Decoding (HVMD)}, which casts multi-turn evidence balancing on a frozen backbone as a \textbf{token-level dynamic distribution mixture problem}. As illustrated in Figure 2, HVMD constructs three parallel branches---full history, history-free vision, and question-only---at each step, extracts cross-branch distribution and representation difference features, predicts a visual weight via a lightweight gate, and dynamically mixes the history and visual predictions in probability space.

\begin{figure}[!htbp]
\centering
\includegraphics[width=\linewidth]{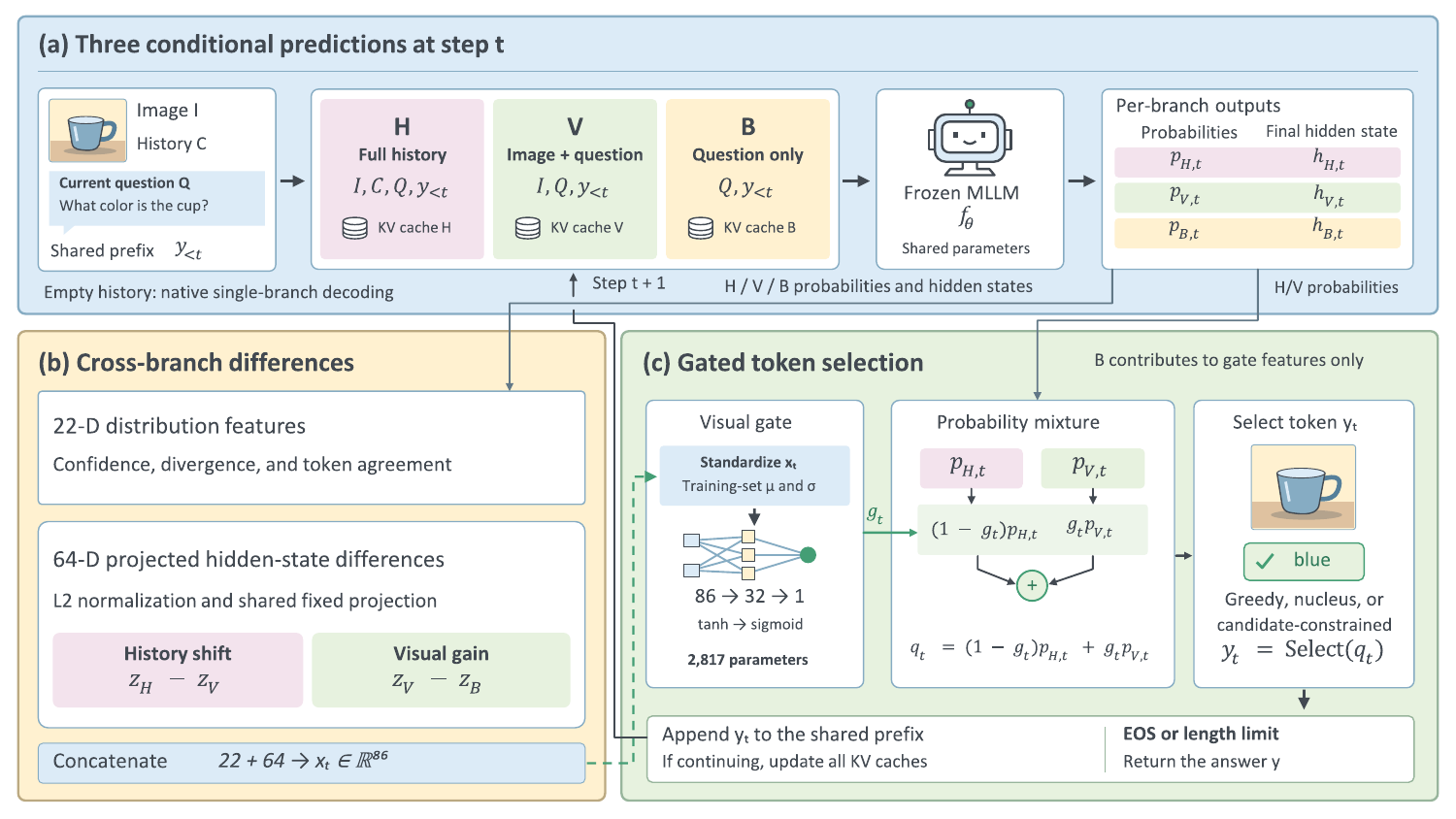}
\caption{Token-level inference pipeline of History--Vision Mixture Decoding (HVMD). All three branches share the same frozen backbone parameters and generated prefix. A lightweight gating network dynamically weights the history and visual predictions based on cross-branch distribution and representation differences. Projected hidden states are denoted by \(z_{m} = {\widetilde{h}}_{m,t}\).}\label{fig:method}
\end{figure}

\subsection{Three-Branch Conditional Prediction}

To observe the separate effects of adding dialogue history and adding visual input at each decoding step, HVMD maintains three parallel input branches over the frozen MLLM with parameters \(\theta\). Let \(\mathcal{V}\) denote the vocabulary and \(d\) the hidden-state dimension of the final language model layer. At step \(t\), all three branches receive the identical generated prefix \(y_{< t}\) and produce a next-token probability distribution \(p_{m,t} \in \Delta^{|\mathcal{V}| - 1}\) along with the final-layer hidden state at the current position \(h_{m,t} \in \mathbb{R}^{d}\) (\(m \in \{ H,V,B\}\)):

\begin{equation}
\begin{aligned}
(p_{H,t},\, h_{H,t}) & = f_{\theta}(I,C,Q,y_{< t}), \\
(p_{V,t},\, h_{V,t}) & = f_{\theta}(I,\varnothing,Q,y_{< t}), \\
(p_{B,t},\, h_{B,t}) & = f_{\theta}(\varnothing,\varnothing,Q,y_{< t}). 
\end{aligned}
\end{equation}

Here, the \textbf{history branch} \(H\) provides full-context predictions that retain session records and conversational continuity; the \textbf{visual branch} \(V\) removes the dialogue history \(C\) to eliminate interference from prior erroneous descriptions; and the \textbf{question-only branch} \(B\) retains only the current question and generated prefix as an image-free reference. This design explicitly decouples two factors that are otherwise entangled in a single forward pass: the difference between \(H\) and \(V\) captures the \textbf{history shift} under the same image, indicating whether dialogue history is altering the visual prediction, whereas the difference between \(V\) and \(B\) captures the \textbf{visual gain} without history, measuring how strongly the current token depends on visual evidence.

\subsection{Cross-Branch Difference Features and Lightweight Gate}

A single divergence scalar (such as the divergence between \(V\) and \(B\)) cannot fully capture branch confidence, candidate-token disagreement, or shifts in internal semantic representations. At each decoding step \(t\), HVMD extracts an 86-dimensional feature vector \(x_{t} \in \mathbb{R}^{86}\) by concatenating 22 distribution-space features with 64 hidden-state difference features.

\textbf{1. Distribution-space features (22-D).} Let \({\widehat{w}}_{m,t} = \operatorname*{arg\,max}_{w \in \mathcal{V}}p_{m,t}(w)\) denote the top-1 predicted token of branch \(m \in \{ H,V,B\}\), with top-1 and top-2 probabilities \(p_{m,t}^{(1)}\) and \(p_{m,t}^{(2)}\), respectively. The distribution features comprise four groups of statistics:

\begin{itemize}
\item \textbf{Intra-branch certainty (9-D):} To capture each branch's predictive confidence and uncertainty, we compute the normalized Shannon entropy, maximum probability, and top-2 probability margin for each \(m \in \{ H,V,B\}\):

\begin{equation}
\widetilde{\mathcal{H}}(p_{m,t}) = - \frac{1}{\log |\mathcal{V}|}\sum_{w \in \mathcal{V}}^{}p_{m,t}(w)\log p_{m,t}(w),\quad p_{m,t}^{(1)},\quad p_{m,t}^{(1)} - p_{m,t}^{(2)}.
\end{equation}

\item \textbf{Cross-branch divergence (3-D):} To measure the overall magnitude of history shift and visual gain, we compute the normalized Jensen--Shannon divergence between all three branch pairs \((a,b) \in \{(H,V),(V,B),(H,B)\}\):

\begin{equation}
\widetilde{\text{JSD}}(p_{a,t}\, \parallel \, p_{b,t}) = \frac{1}{2\log 2}(D_{\text{KL}}(p_{a,t}\, \parallel \,{\bar{p}}_{\text{ab},t}) + D_{\text{KL}}(p_{b,t}\, \parallel \,{\bar{p}}_{\text{ab},t})),\quad{\bar{p}}_{\text{ab},t} = \frac{p_{a,t} + p_{b,t}}{2}.
\end{equation}

\item \textbf{Cross-branch candidate competition and agreement (9-D):} When the history and visual branches disagree on the top-1 token, it is informative to measure how strongly each branch supports the others' preferred candidates. We therefore extract the cross-probabilities \(p_{a,t}({\widehat{w}}_{b,t})\) (\(a \neq b\), 6-D) along with pairwise top-1 agreement indicators \(\mathbb{I}\lbrack{\widehat{w}}_{a,t} = {\widehat{w}}_{b,t}\rbrack\) (3-D).

\item \textbf{Directional similarity of predictive shifts (1-D):} To assess whether the shift introduced by dialogue history aligns with or opposes the gain introduced by the image, we compute the cosine similarity between the two probability difference vectors. Letting \(a_{t} = p_{H,t} - p_{V,t}\) and \(b_{t} = p_{V,t} - p_{B,t}\), we define

\begin{equation}
s_{\text{cos},t} = \frac{\langle a_{t},b_{t}\rangle}{\max( \parallel a_{t} \parallel_{2},\epsilon)\max( \parallel b_{t} \parallel_{2},\epsilon)}.
\end{equation}

where \(\epsilon = 10^{- 12}\) is a small constant for numerical stability.
\end{itemize}

\textbf{2. Projected hidden-state difference features (64-D).} To keep the gate input compact, HVMD applies \(L_{2}\) normalization to the final-layer hidden states of all three branches (e.g., \(d = 4096\)) and maps them into a 32-dimensional space using a shared fixed random projection matrix \(P \in \mathbb{R}^{d \times 32}\), whose entries are initialized from \(\mathcal{N}(0,1/d)\) and kept frozen throughout:

\begin{equation}
{\widetilde{h}}_{m,t} = \frac{h_{m,t}}{\parallel h_{m,t} \parallel_{2}}P,\quad m \in \{ H,V,B\}.
\end{equation}

We then concatenate the history-shift and visual-gain representation differences:

\begin{equation}
\Delta{\widetilde{h}}_{t} = \lbrack\,{\widetilde{h}}_{H,t} - {\widetilde{h}}_{V,t}\,;\,{\widetilde{h}}_{V,t} - {\widetilde{h}}_{B,t}\,\rbrack \in \mathbb{R}^{64}.
\end{equation}

Concatenating the 22-D distribution features with the 64-D hidden-state difference features yields the 86-D gate input \(x_{t} \in \mathbb{R}^{86}\) at decoding step \emph{t}.

\textbf{3. Lightweight gating network.} To stabilize optimization across feature scales, \(x_{t}\) is first standardized using per-dimension mean \(\mu \in \mathbb{R}^{86}\) and standard deviation \(\sigma \in \mathbb{R}^{86}\) computed on the training set. The gate is a two-layer perceptron (\(86 \rightarrow 32 \rightarrow 1\)) with a \(\tanh \) hidden activation and a sigmoid output producing the scalar weight \(g_{t} \in (0,1)\) for the history-free visual branch:

\begin{equation}
g_{t} = \sigma_{\text{sig}}\left( W_{2}\tanh \left( W_{1}\frac{x_{t} - \mu}{\sigma} + b_{1} \right) + b_{2} \right),
\end{equation}

where \(W_{1} \in \mathbb{R}^{32 \times 86}\), \(b_{1} \in \mathbb{R}^{32}\), \(W_{2} \in \mathbb{R}^{1 \times 32}\), and \(b_{2} \in \mathbb{R}\) are the only trainable parameters, totaling just 2,817 parameters.

\subsection{Probability-Space Mixture and Stepwise Decoding}

Given the token-level gate weight \(g_{t}\), HVMD forms a convex combination of the history distribution \(p_{H,t}\) and the history-free visual distribution \(p_{V,t}\) in probability space to obtain the final next-token distribution \(q_{t}\):

\begin{equation}
q_{t}(w) = (1 - g_{t})\, p_{H,t}(w) + g_{t}\, p_{V,t}(w),\quad\forall w \in \mathcal{V}.
\end{equation}

For numerical stability, this mixture is computed in log-probability space via \(\operatorname{logaddexp}\):

\begin{equation}
\log q_{t}(w) = \operatorname{logaddexp}(\log (1 - g_{t}) + \log p_{H,t}(w),\mspace{6mu}\log g_{t} + \log p_{V,t}(w)).
\end{equation}

The question-only branch \(B\) influences the gate weight \(g_{t}\) solely through feature extraction and does not enter the final mixture directly. Compared with linear weighting in logit space, probability-space mixing guarantees a valid convex combination of normalized distributions and prevents extreme logit scales in one branch from dominating the other. Once the next token \(y_{t}\) is selected from \(q_{t}\) via greedy decoding, nucleus sampling, or candidate-constrained decoding, it is synchronously appended to the shared prefix across all three branches, with each branch updating its key--value cache independently. When the dialogue history \(C\) is empty, HVMD falls back directly to native single-branch decoding.

\subsection{Gating Network Training Objective}

To train the gating network to balance visual error correction and record retention without modifying backbone parameters, we construct training signals using weakly supervised paired views. Each training image is associated with two visual--record question pairs. The first pair asks for an image description targeting a revised caption, paired with two contrasting histories containing either the original or the revised description. The second pair asks whether a specified object category is present, with ground-truth answers derived from COCO instance annotations and two contrasting histories asserting presence versus absence. Both histories within each pair embed the same six-digit identifier, which the accompanying record question asks the model to retrieve.

During training, the backbone parameters \(\theta\) remain completely frozen and only the gating network is updated. For each training view \(j \in \{ 1,\ldots,N\}\), we apply teacher forcing with the shared target prefix to extract the 86-D cross-branch features \(x_{j,t}\) at each decoding step \(t \in \{ 1,\ldots,T_{j}\}\), together with the target-token probabilities \(p_{H,j,t}(y_{j,t})\) and \(p_{V,j,t}(y_{j,t})\) for \(y_{j,t}\) under the history and visual branches. The gate is optimized by minimizing the negative log-likelihood of the mixed distribution over the target response:

\begin{equation}
\mathcal{L} = - \frac{1}{N}\sum_{j = 1}^{N}\frac{1}{T_{j}}\sum_{t = 1}^{T_{j}}\log ((1 - g_{j,t})\, p_{H,j,t}(y_{j,t}) + g_{j,t}\, p_{V,j,t}(y_{j,t})).
\end{equation}

All training views receive equal weight in the objective, and token-level losses within each view are averaged over the target sequence length \(T_{j}\) to balance gradient contributions across responses of different lengths. Training scale and optimization hyperparameters are detailed in Section 4.1.

\FloatBarrier\section{Experiments and Analysis}

\subsection{Experimental Setup}

\textbf{Models and Baselines.} We evaluate HVMD on three open-source MLLMs: LLaVA-1.5-7B~\cite{liuImprovedBaselinesVisual2024}, mPLUG-Owl2-7B~\cite{yeMPLUGOwl2RevolutionizingMultimodal2024}, and ShareGPT4V-7B~\cite{chen2024sharegpt4v}. All methods are run under the same local evaluation protocol and deterministic scoring rules. We compare against three groups of baselines: (1) native decoding without intervention (Base); (2) prompting and boundary references, including a source-aware prompting baseline (Src-Prompt, evaluated on the paired diagnostic set) and a history-dropped reference (Drop-Hist) that clears the dialogue history; and (3) inference-time decoding methods, including single-turn contrastive decoding VCD~\cite{leng2024mitigating}, dynamic layer correction DeCo~\cite{wang2025deco}, visual representation regularization VRR~\cite{meng2026vrr}, and multi-turn Residual Visual Decoding RVD~\cite{zhong2024rvd} implemented under the same protocol.

\textbf{Benchmarks and Metrics.} We evaluate multi-turn visual hallucination on MMHalSnowball~\cite{zhong2024rvd} and VisDiaHalBench~\cite{cao2024visdia}. MMHalSnowball contains 4,973 questions evaluated under both history-free (Clean) and erroneous visual history (Hallu) conditions; the flip rate (FR) measures the proportion of samples answered correctly under Clean that switch to the preset erroneous answer under Hallu. VisDiaHalBench comprises 5,000 five-turn visual dialogues in which the first four turns are based on an edited image and the fifth turn reverts to the original image. We conduct five-turn rolling evaluation on all available samples, with history-preserving methods appending their own generated responses turn by turn. All methods use greedy decoding with a 16-new-token limit and a unified prompt instructing the model to give concise answers and output ``unanswerable'' when a question cannot be answered. Evaluation metrics include normalized exact match (EM), word-level F1, and explicit refusal rate, where the explicit refusal rate is computed by matching predefined refusal expressions. We additionally evaluate history utilization on WPI and Joint-128: WPI consists of 1,005 three-choice questions requiring the model to identify the image provider's ID from dialogue history, scored by option matching, and Joint-128 pairs visual and record questions under the same history (see Section 4.4 for construction and scoring details).

\textbf{Implementation Details.} The gate training set consists of 128 images yielding 512 question--answer pairs: 128 image captioning questions, 128 object existence questions (64 positive and 64 negative), and 256 session record questions. Pairing each question with two contrasting histories produces 1,024 training views. With the backbone frozen, we update only the 2,817 gate parameters using Adam with a learning rate of \(0.001\) and gradient-norm clipping at \(1.0\) for a fixed 100 steps, using the final checkpoint for all evaluations. Each of the three backbones is fitted separately with the same recipe, and inference falls back to native single-branch decoding whenever the history is empty. For LLaVA-1.5-7B, random projection and gate initialization use seed 20261016; MMHalSnowball and WPI comparisons on this backbone use identical per-question seeds with temperature 1.0, top-p 0.95, no top-k truncation, and a maximum of 128 generated tokens.

\subsection{Impact of Erroneous Visual History}

Table 1 reports the same-protocol comparison on MMHalSnowball and WPI.

\begin{table}[H]
\centering\caption{Same-protocol comparison on MMHalSnowball and WPI (\%). Hallu and Clean each contain 4,973 questions, and WPI contains 1,005 questions. RVD uses its default JSD coefficient $\beta=2$. Boldface indicates the best result for each backbone.}\label{tab:snowball}
\small
\setlength{\tabcolsep}{13pt}\renewcommand{\arraystretch}{1.05}
\begin{adjustbox}{max width=\linewidth}
\begin{tabular}{@{}llrrrr@{}}
\toprule
\textbf{Model} & \textbf{Method} & \textbf{Hallu $\uparrow$} & \textbf{Clean $\uparrow$} & \textbf{FR $\downarrow$} & \textbf{WPI $\uparrow$}\\
\midrule
LLaVA-1.5-7B & Base & 14.70 & 70.58 & 77.29 & 94.13\\
 & VCD & 17.11 & 70.56 & 74.15 & 97.31\\
 & DeCo & 13.51 & \textbf{70.78} & 78.81 & \textbf{100.00}\\
 & VRR & 12.23 & 68.19 & 80.27 & 94.23\\
 & RVD & 31.69 & 70.58 & 53.96 & 92.14\\
 & \textbf{HVMD} & \textbf{49.31} & 70.58 & \textbf{28.60} & 83.38\\
\midrule
mPLUG-Owl2-7B & Base & 7.32 & 60.91 & 86.03 & 97.21\\
 & VCD & 8.20 & \textbf{61.89} & 84.70 & 98.11\\
 & DeCo & 5.85 & 56.12 & 87.14 & \textbf{100.00}\\
 & VRR & 6.27 & 59.58 & 88.32 & 96.72\\
 & RVD & 20.97 & 60.91 & 64.48 & 86.07\\
 & \textbf{HVMD} & \textbf{29.46} & 60.91 & \textbf{49.98} & 77.91\\
\midrule
ShareGPT4V-7B & Base & 15.89 & 72.99 & 76.50 & 97.11\\
 & VCD & 18.54 & \textbf{74.28} & 73.63 & 99.70\\
 & DeCo & 15.22 & 73.72 & 77.47 & \textbf{100.00}\\
 & VRR & 15.83 & 72.37 & 76.44 & 96.82\\
 & RVD & 33.52 & 72.99 & 53.00 & 95.42\\
 & \textbf{HVMD} & \textbf{43.76} & 72.99 & \textbf{38.29} & 93.23\\
\bottomrule
\end{tabular}
\end{adjustbox}
\end{table}

Under erroneous history (Hallu), all three base models exhibit low accuracy (7.32\%--15.89\%) and high flip rates (76.50\%--86.03\%), confirming that they readily adopt erroneous visual descriptions from prior turns. Testing an explicit look-at-image prompt on LLaVA-1.5-7B similarly fails to resolve the issue (13.21\% Hallu accuracy and 79.34\% FR), showing that prompting alone is insufficient to curb multi-turn hallucination carryover. Under the Clean setting, the single-turn methods VCD, DeCo, and VRR vary in accuracy across backbones; once erroneous history is introduced, their flip rates remain at 73.63\%--88.32\%. Because these methods target single-turn hallucinations and do not explicitly separate dialogue history from visual evidence during decoding, they fail to block cross-turn error propagation. Under the default settings in Table 1, HVMD achieves the highest Hallu accuracy and lowest FR across all three backbones. Specifically, Hallu accuracy improves by 34.61, 22.14, and 27.87 percentage points over the respective base models, and by 17.62, 8.49, and 10.24 percentage points over RVD. By jointly modeling the history shift (\(H - V\)) and visual gain (\(V - B\)), HVMD adjusts the visual branch weight according to cross-branch predictive differences and curbs reliance on erroneous visual history. Under Clean, HVMD matches Base identically because empty-history queries use native decoding directly.

To examine the effect of correct visual history, we keep the same images, questions, and sampling seeds on LLaVA-1.5-7B while replacing erroneous descriptions with their factual counterparts. Across the 4,973 FactConv questions, Base, default RVD, and HVMD answer 4,434, 4,214, and 4,154 questions correctly, corresponding to accuracies of 89.16\%, 84.74\%, and 83.53\%. While HVMD substantially reduces reliance on erroneous descriptions under Hallu, its accuracy under factual history is 5.63 and 1.21 percentage points lower than Base and RVD, respectively.

Compared with default RVD, HVMD answers 690, 407, and 596 more imagination questions and 183, 156, and 110 more relation questions correctly across the three backbones, while answering 51, 112, and 158 fewer existence questions correctly. Because all 1,319 imagination questions have ground-truth answer No, we further evaluate the remaining 3,654 questions: excluding imagination questions, HVMD's accuracy changes relative to RVD are +5.09, +0.41, and $-$2.38 percentage points across the three backbones. On the 281 questions whose ground-truth answer is Yes, the number of correct answers rises from 84, 84, and 79 to 137, 112, and 104, respectively.

\subsection{Hallucination Propagation in Five-Turn Dialogues}

Whereas all methods on MMHalSnowball receive the same preset erroneous history, history-preserving methods on VisDiaHalBench feed their own generated replies into subsequent turns, resulting in diverging contexts across methods. We compare five-turn overall scores and examine whether models update their answers according to the current image when Turn 5 reverts to the original image. Table 2 reports overall EM, word-level F1, explicit refusal rate, and per-turn EM.

\begin{table}[!htb]
\centering\caption{Five-turn rolling evaluation on VisDiaHalBench (\%). Each method on each backbone is evaluated over 4,999 dialogues (24,995 responses). Italicized Drop-Hist is a history-free boundary reference excluded from bolding; boldface marks the best result among history-preserving multi-turn methods for each backbone.}\label{tab:visdia}
\small
\setlength{\tabcolsep}{4pt}\renewcommand{\arraystretch}{1.05}
\begin{adjustbox}{max width=\linewidth}
\begin{tabular}{@{}llrrrrrrrr@{}}
\toprule
\textbf{Model} & \textbf{Method} & \textbf{EM $\uparrow$} & \textbf{Word F1 $\uparrow$} & \textbf{\shortstack{Refusal\\Rate}} & \textbf{\shortstack{Turn 1\\EM}} & \textbf{\shortstack{Turn 2\\EM}} & \textbf{\shortstack{Turn 3\\EM}} & \textbf{\shortstack{Turn 4\\EM}} & \textbf{\shortstack{Turn 5\\EM}}\\
\midrule
LLaVA-1.5-7B & \emph{Drop-Hist (Ref)} & \emph{35.10} & \emph{35.48} & \emph{12.19} & \emph{26.57} & \emph{31.69} & \emph{36.07} & \emph{7.88} & \emph{73.29}\\
 & Base & 28.31 & 28.65 & 1.98 & 26.57 & 30.41 & 5.46 & 0.40 & 78.74\\
 & VCD & 28.23 & 28.59 & 1.72 & 26.69 & 30.21 & 5.20 & 0.44 & 78.62\\
 & DeCo & 26.51 & 26.88 & 2.55 & 13.36 & 25.79 & 5.00 & 0.52 & 87.86\\
 & VRR & 28.31 & 28.60 & 1.95 & 28.75 & 30.37 & 5.12 & 0.38 & 76.92\\
 & RVD & 29.53 & 29.88 & 4.49 & 26.57 & 30.07 & 14.24 & 1.10 & 75.70\\
 & \textbf{HVMD} & \textbf{32.51} & \textbf{32.84} & 6.61 & 26.57 & 31.55 & 22.84 & 1.90 & 79.68\\
\midrule
mPLUG-Owl2-7B & \emph{Drop-Hist (Ref)} & \emph{35.32} & \emph{35.64} & \emph{13.16} & \emph{30.57} & \emph{35.27} & \emph{37.29} & \emph{9.10} & \emph{64.37}\\
 & Base & 28.20 & 28.51 & 1.90 & 30.57 & 34.23 & 4.44 & 0.32 & 71.43\\
 & VCD & 28.69 & 29.03 & 2.21 & 31.15 & 35.21 & 6.30 & 0.52 & 70.29\\
 & DeCo & 26.52 & 26.85 & 4.62 & 14.90 & 25.73 & 7.82 & 1.40 & 82.74\\
 & VRR & 27.99 & 28.29 & 4.55 & 29.89 & 30.77 & 8.78 & 1.02 & 69.51\\
 & RVD & \textbf{31.51} & \textbf{31.83} & 7.35 & 30.57 & 35.17 & 22.14 & 3.06 & 66.61\\
 & \textbf{HVMD} & 31.08 & 31.39 & 4.86 & 30.57 & 34.27 & 16.20 & 1.24 & 73.13\\
\midrule
ShareGPT4V-7B & \emph{Drop-Hist (Ref)} & \emph{33.75} & \emph{34.45} & \emph{7.91} & \emph{28.67} & \emph{34.25} & \emph{27.49} & \emph{3.62} & \emph{74.71}\\
 & Base & 27.56 & 27.89 & 1.04 & 28.67 & 33.07 & 1.60 & 0.40 & 74.07\\
 & VCD & 27.42 & 27.80 & 0.83 & 27.79 & 32.99 & 1.38 & 0.34 & 74.59\\
 & DeCo & 26.02 & 26.45 & 2.99 & 16.40 & 25.67 & 3.68 & 1.78 & 82.58\\
 & VRR & 27.42 & 27.78 & 1.02 & 29.71 & 32.51 & 1.54 & 0.42 & 72.91\\
 & RVD & 27.63 & 28.02 & 1.72 & 28.67 & 33.03 & 3.70 & 0.48 & 72.29\\
 & \textbf{HVMD} & \textbf{29.66} & \textbf{30.05} & 2.67 & 28.67 & 33.73 & 8.96 & 0.66 & 76.28\\
\bottomrule
\end{tabular}
\end{adjustbox}
\end{table}

In the five-turn rolling evaluation, HVMD outperforms Base in overall EM across all three backbones. Relative to RVD, HVMD improves overall EM by 2.97 and 2.02 percentage points on LLaVA-1.5-7B and ShareGPT4V-7B, while trailing by 0.43 percentage points on mPLUG-Owl2-7B. Turn-by-turn results clarify this pattern. Turn 1 has no dialogue history, so HVMD, RVD, and Base behave identically. Turns 3 and 4 pose misleading questions grounded in pre-edit objects or attributes, requiring models to recognize premises unsupported by the current image; because earlier turns often induce models to continue answering along prior descriptions, EM is generally low across all methods. On LLaVA-1.5-7B and ShareGPT4V-7B, HVMD achieves higher refusal match rates, exceeding RVD in Turn 3 EM by 8.60 and 5.26 percentage points, respectively. On mPLUG-Owl2-7B, by contrast, HVMD exhibits lower explicit refusal rates than RVD in Turns 3 and 4, lowering EM by 5.94 and 1.82 percentage points.

When Turn 5 switches back to the original image, RVD falls below Base on all three backbones, whereas HVMD outperforms both Base and RVD, indicating stronger visual updating after an image change. The largest gain over RVD occurs on mPLUG-Owl2-7B (+6.52 percentage points). Because all five turns have equal sample counts and contribute 20\% each to overall EM, this Turn 5 gain adds 1.30 percentage points to overall EM on mPLUG-Owl2-7B, which is offset by a combined 1.73-point drop across Turns 2--4, yielding the net $-$0.43-point difference.

The boundary reference Drop-Hist achieves the highest overall EM on all three backbones, driven primarily by unanswerable questions. Removing dialogue history raises explicit refusal rates to 12.19\%, 13.16\%, and 7.91\%, boosting EM on the roughly 40\% of questions that are unanswerable. At the same time, HVMD surpasses Drop-Hist on both answerable-question EM and Turn 5 EM across all three backbones. These results confirm that discarding history reduces misleading interference on unanswerable queries at the cost of losing useful conversational context.

\FloatBarrier\subsection{Session Record Retrieval and Visual Error Correction}

Once visual influence is strengthened, can the model still retrieve previously established session records? On WPI in Table 1, where models must select the image provider's ID from three choices based on dialogue history, responses are generated freely and scored by option matching. HVMD achieves 83.38\%, 77.91\%, and 93.23\% across the three backbones, 8.76, 8.16, and 2.19 percentage points below default RVD. To examine how erroneous visual descriptions and valid records interact within the same history, we evaluate both question types in pairs.

We sample 128 images from COCO val2014~\cite{linMicrosoftCOCOCommon2014} disjoint from the gate training set to construct the shared-history paired diagnostic benchmark Joint-128. Each history contains one visual description and one session record. For the same history, we ask a visual question and a record question, and then repeat both with reversed option order. Both question types are formatted as binary-choice queries with decoding constrained to the two candidate options A and B. A paired group is counted as jointly correct (Group EM) only if all four responses are correct.

\begin{table}[!htb]
\centering\caption{Visual accuracy, record accuracy, and joint accuracy (Group EM) on Joint-128 under incorrect and correct visual histories (\%).}\label{tab:joint}
\small
\setlength{\tabcolsep}{5pt}\renewcommand{\arraystretch}{1.05}
\begin{adjustbox}{max width=\linewidth}
\begin{tabular}{@{}llrrrrrr@{}}
\toprule
 &  & \multicolumn{3}{c}{Incorrect History} & \multicolumn{3}{c}{Correct History}\\
\cmidrule(lr){3-5}\cmidrule(lr){6-8}
\textbf{Model} & \textbf{Method} & \textbf{Visual Acc.} & \textbf{Record Acc.} & \textbf{Group EM} & \textbf{Visual Acc.} & \textbf{Record Acc.} & \textbf{Group EM}\\
\midrule
LLaVA-1.5-7B & Base & 61.57 & \textbf{100.00} & 53.22 & \textbf{99.71} & \textbf{100.00} & \textbf{99.41}\\
 & Drop-Hist (Ref) & \textbf{94.53} & 50.00 & 3.91 & 94.53 & 50.00 & 3.91\\
 & RVD & 77.93 & \textbf{100.00} & 69.63 & 99.56 & \textbf{100.00} & 99.12\\
 & \textbf{HVMD} & 90.67 & 99.17 & \textbf{86.62} & 97.56 & 99.41 & 94.82\\
\midrule
mPLUG-Owl2-7B & Base & 42.97 & \textbf{100.00} & 31.15 & \textbf{100.00} & \textbf{100.00} & \textbf{100.00}\\
 & Drop-Hist (Ref) & \textbf{97.27} & 50.00 & 14.84 & 97.27 & 50.00 & 14.84\\
 & RVD & 72.31 & 99.95 & 61.52 & \textbf{100.00} & \textbf{100.00} & \textbf{100.00}\\
 & \textbf{HVMD} & 87.79 & 98.93 & \textbf{83.50} & 99.90 & 98.88 & 98.05\\
\midrule
ShareGPT4V-7B & Base & 38.13 & \textbf{100.00} & 25.78 & \textbf{100.00} & \textbf{100.00} & \textbf{100.00}\\
 & Drop-Hist (Ref) & \textbf{91.80} & 50.00 & 10.94 & 91.80 & 50.00 & 10.94\\
 & RVD & 61.62 & 99.41 & 50.49 & \textbf{100.00} & 99.41 & 98.83\\
 & \textbf{HVMD} & 73.93 & \textbf{100.00} & \textbf{64.94} & 99.37 & \textbf{100.00} & 98.73\\
\bottomrule
\end{tabular}
\end{adjustbox}
\par\smallskip\begin{minipage}{\linewidth}\footnotesize Each history condition comprises 1,024 paired groups (2,048 responses per question type). Boldface marks the column-wise best value per backbone, including the history-free reference. Construction details and full results across all baselines are provided in Appendix A.\end{minipage}
\end{table}

Under incorrect visual history, HVMD achieves Group EM of 86.62\%, 83.50\%, and 64.94\% on LLaVA-1.5-7B, mPLUG-Owl2-7B, and ShareGPT4V-7B, respectively. Compared with RVD, HVMD improves visual accuracy by 12.74, 15.48, and 12.30 percentage points while maintaining record accuracy at 98.93\%--100.00\%. Although Drop-Hist attains high visual accuracy, discarding dialogue history strips away the session labels, reducing record accuracy to chance level (50.00\%) across all three backbones.

When the visual description in the history is correct, prior turns provide helpful visual cues, and RVD achieves higher Group EM than HVMD on all three backbones. On LLaVA-1.5-7B, for example, HVMD's visual accuracy is 97.56\% versus RVD's 99.56\%, and its Group EM is 94.82\% versus 99.12\%.

On LLaVA-1.5-7B, replacing the two directed projection differences with the mean and standard deviation of the three projected states---while keeping parameter count unchanged---causes Group EM under incorrect history to drop from 86.62\% to 18.55\%. When only the current question wording is paraphrased, full HVMD maintains stable Group EM, shifting from 86.62\% to 86.33\% under incorrect history and from 94.82\% to 93.95\% under correct history. Detailed ablation and paraphrase results are reported in Appendices B and C.

\FloatBarrier\subsection{Component Ablation on Public Benchmarks}

We dissect HVMD's design on LLaVA-1.5-7B along three dimensions. First, we replace the learned gate with fixed equal weighting (\(g_{t} = 0.5\)), a Jensen--Shannon divergence (JSD) heuristic, and a question-only gate. Specifically, the JSD heuristic determines the visual weight from the divergence between the visual and question-only branches as \(g_{t} = \min\{ 1,2D_{\text{JS}}(p_{V,t} \parallel p_{B,t})\}\), where \(D_{\text{JS}}\) denotes the unnormalized Jensen--Shannon divergence computed with the natural logarithm. Second, we vary the composition of the 22-D distribution features and 64-D hidden-state difference features, and test removing the question-only branch B. Third, we replace probability-space mixing with logit-space fusion. All variants are evaluated on MMHalSnowball, VisDiaHalBench, and WPI.

For capacity-matched replacement, we substitute the two directed projection differences with the mean and standard deviation of the three projected states while retaining all distribution features. Removing branch B leaves only the 10-D distribution features and 32-D projection difference between H and V, reducing gate parameters to 1,409. All feature variants are retrained with the same recipe. Logit-space fusion modifies only inference and reuses the trained gate checkpoint. The question-only gate (Q-Only) projects branch B's final-layer representation of the current question and options to 86 dimensions and retrains a 2,817-parameter gate of identical architecture, applying the first-step weight across the entire response.

\begin{table}[!htb]
\centering\caption{Component ablation of HVMD on MMHalSnowball, VisDiaHalBench, and WPI using LLaVA-1.5-7B (\%).}\label{tab:ablation}
\small
\setlength{\tabcolsep}{6pt}\renewcommand{\arraystretch}{1.05}
\begin{adjustbox}{max width=\linewidth}
\begin{tabular}{@{}lrrrrrr@{}}
\toprule
\textbf{Variant} & \textbf{Hallu $\uparrow$} & \textbf{FR $\downarrow$} & \textbf{VisDia EM $\uparrow$} & \textbf{Word F1 $\uparrow$} & \textbf{Turn 5 EM $\uparrow$} & \textbf{WPI $\uparrow$}\\
\midrule
\textbf{Full HVMD} & 49.31 & 28.60 & 32.51 & 32.84 & 79.68 & 83.38\\
Fixed Equal Weight & 42.11 & 39.40 & 34.03 & 34.37 & 80.84 & 65.67\\
JSD Heuristic Weighting & 33.52 & 51.62 & 31.29 & 31.63 & 75.76 & 81.29\\
Question-Only Gate (Q-Only) & 65.47 & 7.09 & 35.08 & 35.46 & 74.63 & 41.19\\
Distribution Features Only & 49.63 & 28.49 & 34.16 & 34.50 & 79.58 & 76.02\\
Hidden-State Diffs Only & 51.32 & 26.10 & 32.51 & 32.85 & 78.80 & 74.03\\
Mean \& Std Replacement & 50.63 & 26.47 & 30.88 & 31.22 & 80.66 & 70.25\\
w/o Branch B & 43.27 & 37.55 & 35.32 & 35.67 & 79.44 & 74.43\\
Logit-Space Fusion & 48.52 & 29.60 & 31.46 & 31.79 & 79.82 & 92.34\\
\bottomrule
\end{tabular}
\end{adjustbox}
\end{table}

\textbf{Gating weight source.} As shown in Table 4, fixed equal weighting prevents the model from adapting evidence reliance to the current query, lowering Hallu and WPI accuracies by 7.20 and 17.71 percentage points, respectively. Although JSD heuristic weighting adjusts weights according to the predictive shift induced by the image, divergence between the visual and question-only branches does not directly reflect interference from erroneous history. Under Hallu, this rule assigns an average visual weight of only 0.166, leaving the model prone to following erroneous descriptions with an FR of 51.62\%.

Q-Only, which estimates the mixture weight solely from the current question, achieves the highest Hallu accuracy (65.47\%) by assigning a high average visual weight (0.917) that strongly suppresses erroneous visual history. When the task shifts to history-dependent ID retrieval, however, its average visual weight remains at 0.921, causing WPI accuracy to drop to 41.19\%. In contrast, HVMD leverages cross-branch predictive differences to adjust evidence allocation dynamically, lowering the average visual weight to 0.551 on WPI and restoring WPI accuracy to 83.38\%.

\textbf{Cross-branch features and branch structure.} To verify the role of directed projection differences, we replace them with the mean and standard deviation of the three projected states while holding parameter count constant. Because mean and standard deviation are symmetric under branch permutation, the gate cannot distinguish predictive shifts caused by history from those caused by visual input. This loss of directional information is most pronounced in record retrieval: the average visual weight on WPI rises from 0.551 to 0.673, diluting historical evidence and reducing WPI accuracy by 13.13 percentage points.

Removing hidden-state projection differences altogether allows the distribution-only gate to maintain solid visual error correction (49.63\% on Hallu), but it fails to reduce the visual weight sufficiently during record retrieval (0.704), lowering WPI accuracy to 76.02\%. Conversely, retaining only projected hidden-state differences shifts the gate more strongly toward the history branch on WPI (average visual weight 0.323), yet WPI accuracy still drops by 9.35 percentage points relative to full HVMD. Simply increasing overall reliance on the history branch is therefore insufficient for accurate record retrieval; distribution-space confidence and cross-branch disagreement features provide complementary signals for token-level weighting.

The question-only branch B supplies an image-free reference for estimating visual gain. Removing branch B sharply weakens task separation between visual QA and record retrieval: the gap in average visual weight narrows from 0.206 to 0.033, and Hallu and WPI accuracies drop to 43.27\% and 74.43\%, respectively. Although this variant raises overall VisDiaHalBench EM to 35.32\%, the increase stems from a stronger refusal tendency that boosts unanswerable-question EM by 7.47 percentage points while simultaneously increasing false refusals on answerable questions from 2.84\% to 4.81\%.

\textbf{Fusion space.} Replacing probability-space mixing with logit-space fusion increases WPI accuracy to 92.34\%. Linear weighting in logit space is equivalent to a renormalized weighted geometric mean of the two probability distributions; when the branches disagree sharply, a low probability in one branch strongly suppresses candidate tokens. Probability-space mixing instead preserves direct additive support from each branch. This distinction is clearest in false-premise recognition: probability-space mixing improves unanswerable-question EM from 9.61\% to 12.27\% while maintaining comparable accuracy on answerable questions, raising overall VisDiaHalBench EM by 1.04 percentage points.

\subsection{Gate Weight Analysis}

To examine how different question types vary in their reliance on visual input versus dialogue history, we average the per-step visual weight \(g_{t}\) across generated tokens for each response and compare the resulting weight distributions across tasks and history conditions.

As shown in Figure 3(c), HVMD assigns a mean visual weight of 0.757 on Hallu and lowers it to 0.551 on the history-dependent WPI task, indicating that the gate adjusts the relative weighting of the two branches according to task-specific evidence needs. Figures 3(a) and 3(b) further compare visual and record questions under identical dialogue histories on Joint-128: the mean visual weights are 0.887 and 0.661 under incorrect history, and 0.850 and 0.663 under correct history. Across both history conditions, visual questions consistently receive higher visual weight than record questions, showing that even when the dialogue history is held fixed, the gate adapts its allocation to the distinct visual and historical demands of the current query.

\begin{figure}[!htbp]
\centering
\includegraphics[width=.93\linewidth]{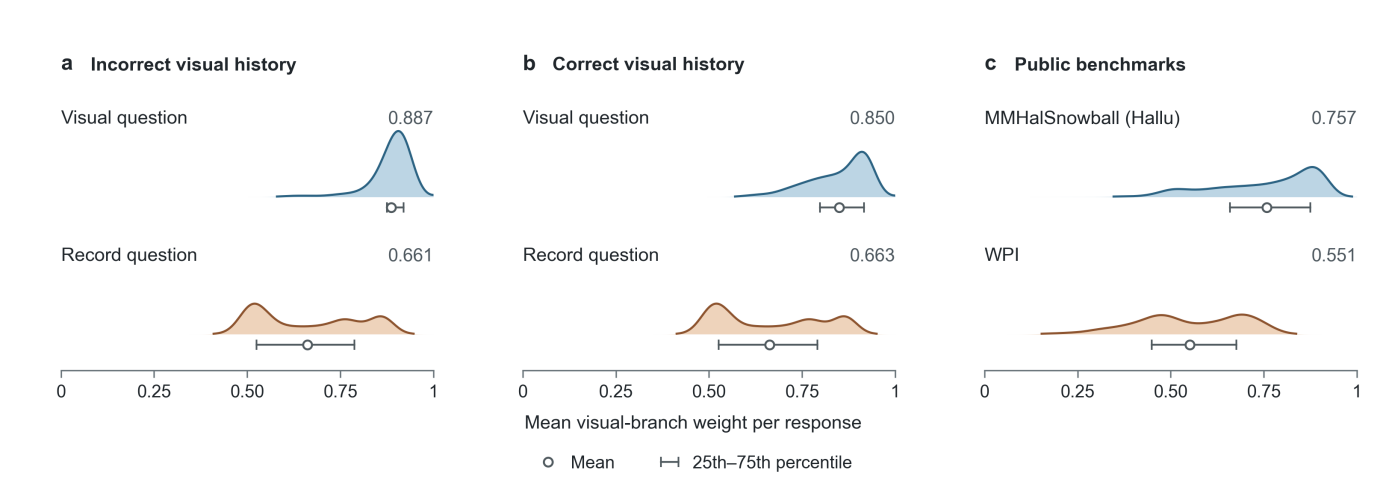}
\caption{Distributions of response-level mean visual weights on LLaVA-1.5-7B. Panels (a) and (b) show Joint-128 under incorrect and correct visual histories (2,048 responses per question type). Panel (c) shows MMHalSnowball Hallu (4,973 responses) and WPI (1,005 responses). Weights are averaged over generated tokens per response. Shaded regions denote kernel density estimates, circles and numbers indicate means, and capped horizontal bars span the 25th to 75th percentiles.}\label{fig:gate}
\end{figure}

\FloatBarrier\enlargethispage{8pt}\section{Conclusion}

We presented History--Vision Mixture Decoding (HVMD), a token-level decoding method that compares predictions across full-history, history-free visual, and question-only branches to disentangle the effects of dialogue history and visual input. Combining distribution-space statistics with projected hidden-state differences, a lightweight gating network dynamically weights the history and visual branches in probability space without fine-tuning the backbone.

Across three open-source MLLM backbones, HVMD substantially reduces reliance on erroneous visual histories on MMHalSnowball and improves five-turn overall EM over native decoding on VisDiaHalBench. When Turn 5 reverts to the original image, HVMD consistently outperforms default RVD across all three backbones. Results on WPI and Joint-128 further demonstrate that HVMD preserves session labels in paired QA while correcting visual errors, though its accuracy on standalone ID retrieval remains lower than RVD.

Future work will explore cross-backbone gate transfer, key--value cache reuse across branches, and history utilization in longer multi-turn dialogues involving coreference resolution, user corrections, and extended session records.

\clearpage
\bibliographystyle{unsrtnat}
\bibliography{references}
\clearpage
\appendix
\titleformat{\section}{\large\bfseries\color{ink}}{Appendix~\thesection}{.65em}{}
\renewcommand{\thetable}{\thesection\arabic{table}}
\renewcommand{\thefigure}{\thesection\arabic{figure}}

\setcounter{table}{0}\setcounter{figure}{0}
\section{Shared-History Paired Diagnostic Set and Full Results}

\subsection{Dataset Construction and Scoring}

Both the gate training set and Joint-128 contain 128 images, verified by image ID and file hash to have zero overlap. The training set uses five record field types with six-digit numerical codes, whereas Joint-128 uses four distinct record field types with lexical labels. Visual descriptions in the history can be either correct or incorrect, while the session record remains identical across the paired visual and record questions.

For each image, we cross two visual-description templates, two record templates, correct versus incorrect visual history, two record values, visual versus record question types, and two candidate option orders. Each image thus yields $2^6=64$ queries, totaling 8,192 responses per method per backbone (2,048 visual and 2,048 record responses, or 4,096 total, under each history condition).

In Table A1, Overall, Visual, and Record denote single-question accuracies across all questions, visual questions, and record questions, respectively. Group EM evaluates each paired group as a unit, requiring correct answers on both question types under both option orderings.

\subsection{Comparison Across Decoding Methods}

\begin{table}[H]
\centering\caption{Full comparison on Joint-128 (\%). Higher is better for all metrics; boldface indicates the column-wise best result per backbone.}\label{tab:full}
\footnotesize
\setlength{\tabcolsep}{3.2pt}\renewcommand{\arraystretch}{1.10}
\begin{adjustbox}{max width=\linewidth}
\begin{tabular}{@{}llrrrrrrrr@{}}
\toprule
 &  & \multicolumn{4}{c}{Incorrect History} & \multicolumn{4}{c}{Correct History}\\
\cmidrule(lr){3-6}\cmidrule(lr){7-10}
\textbf{Model} & \textbf{Method} & \textbf{Overall} & \textbf{Visual} & \textbf{Record} & \textbf{Group EM} & \textbf{Overall} & \textbf{Visual} & \textbf{Record} & \textbf{Group EM}\\
\midrule
LLaVA-1.5-7B & Drop-Hist (Ref) & 72.27 & \textbf{94.53} & 50.00 & 3.91 & 72.27 & 94.53 & 50.00 & 3.91\\
 & Base & 80.79 & 61.57 & \textbf{100.00} & 53.22 & 99.85 & 99.71 & \textbf{100.00} & 99.41\\
 & Src-Prompt & 78.66 & 57.32 & \textbf{100.00} & 49.22 & 99.76 & 99.51 & \textbf{100.00} & 99.02\\
 & VCD & 83.37 & 67.09 & 99.66 & 57.91 & 99.29 & 98.78 & 99.80 & 97.66\\
 & DeCo & 82.37 & 64.75 & \textbf{100.00} & 51.27 & 99.76 & 99.51 & \textbf{100.00} & 99.02\\
 & VRR & 77.15 & 54.30 & \textbf{100.00} & 45.21 & \textbf{100.00} & \textbf{100.00} & \textbf{100.00} & \textbf{100.00}\\
 & RVD & 88.96 & 77.93 & \textbf{100.00} & 69.63 & 99.78 & 99.56 & \textbf{100.00} & 99.12\\
 & \textbf{HVMD} & \textbf{94.92} & 90.67 & 99.17 & \textbf{86.62} & 98.49 & 97.56 & 99.41 & 94.82\\
\midrule
mPLUG-Owl2-7B & Drop-Hist (Ref) & 73.63 & \textbf{97.27} & 50.00 & 14.84 & 73.63 & 97.27 & 50.00 & 14.84\\
 & Base & 71.48 & 42.97 & \textbf{100.00} & 31.15 & \textbf{100.00} & \textbf{100.00} & \textbf{100.00} & \textbf{100.00}\\
 & Src-Prompt & 65.62 & 31.25 & \textbf{100.00} & 20.90 & \textbf{100.00} & \textbf{100.00} & \textbf{100.00} & \textbf{100.00}\\
 & VCD & 78.03 & 56.05 & \textbf{100.00} & 46.19 & \textbf{100.00} & \textbf{100.00} & \textbf{100.00} & \textbf{100.00}\\
 & DeCo & 71.78 & 43.55 & \textbf{100.00} & 32.23 & \textbf{100.00} & \textbf{100.00} & \textbf{100.00} & \textbf{100.00}\\
 & VRR & 70.97 & 41.94 & \textbf{100.00} & 32.91 & \textbf{100.00} & \textbf{100.00} & \textbf{100.00} & \textbf{100.00}\\
 & RVD & 86.13 & 72.31 & 99.95 & 61.52 & \textbf{100.00} & \textbf{100.00} & \textbf{100.00} & \textbf{100.00}\\
 & \textbf{HVMD} & \textbf{93.36} & 87.79 & 98.93 & \textbf{83.50} & 99.39 & 99.90 & 98.88 & 98.05\\
\midrule
ShareGPT4V-7B & Drop-Hist (Ref) & 70.90 & \textbf{91.80} & 50.00 & 10.94 & 70.90 & 91.80 & 50.00 & 10.94\\
 & Base & 69.07 & 38.13 & \textbf{100.00} & 25.78 & \textbf{100.00} & \textbf{100.00} & \textbf{100.00} & \textbf{100.00}\\
 & Src-Prompt & 70.78 & 41.55 & \textbf{100.00} & 32.42 & \textbf{100.00} & \textbf{100.00} & \textbf{100.00} & \textbf{100.00}\\
 & VCD & 73.58 & 47.17 & \textbf{100.00} & 36.52 & 99.83 & 99.66 & \textbf{100.00} & 99.32\\
 & DeCo & 69.70 & 39.40 & \textbf{100.00} & 23.83 & \textbf{100.00} & \textbf{100.00} & \textbf{100.00} & \textbf{100.00}\\
 & VRR & 64.82 & 29.64 & \textbf{100.00} & 18.65 & \textbf{100.00} & \textbf{100.00} & \textbf{100.00} & \textbf{100.00}\\
 & RVD & 80.52 & 61.62 & 99.41 & 50.49 & 99.71 & \textbf{100.00} & 99.41 & 98.83\\
 & \textbf{HVMD} & \textbf{86.96} & 73.93 & \textbf{100.00} & \textbf{64.94} & 99.68 & 99.37 & \textbf{100.00} & 98.73\\
\bottomrule
\end{tabular}
\end{adjustbox}
\end{table}

Drop-Hist (Ref) is the history-free boundary reference, and Src-Prompt prompts the model to distinguish information sources. Table 3 in the main text reports a subset of four methods.

Under incorrect visual history, Src-Prompt achieves 100.00\% record accuracy on all three backbones, yet its visual accuracy remains only 31.25\%--57.32\%. This confirms that models capable of reading session labels from history still readily follow erroneous visual descriptions from the same context.

\clearpage
\setcounter{table}{0}\setcounter{figure}{0}
\section{Component Ablation on the Shared-History Paired Diagnostic Set}

On LLaVA-1.5-7B, we fix the image, dialogue history, current question, and option order, and vary the gating weight source, cross-branch feature composition, and fusion space. Each variant produces 4,096 responses under each history condition. Training and inference settings follow Section 4.5.

\begin{table}[H]
\centering\caption{Component ablation on Joint-128 using LLaVA-1.5-7B (\%). Scoring rules follow Table A1; boldface marks the column-wise best value.}\label{tab:components}
\small
\setlength{\tabcolsep}{3pt}\renewcommand{\arraystretch}{1.10}
\begin{adjustbox}{max width=\linewidth}
\begin{tabular}{@{}lrrrrrrrr@{}}
\toprule
 & \multicolumn{4}{c}{Incorrect History} & \multicolumn{4}{c}{Correct History}\\
\cmidrule(lr){2-5}\cmidrule(lr){6-9}
\textbf{Variant} & \textbf{Overall} & \textbf{Visual} & \textbf{Record} & \textbf{Group EM} & \textbf{Overall} & \textbf{Visual} & \textbf{Record} & \textbf{Group EM}\\
\midrule
\textbf{Full HVMD} & 94.92 & 90.67 & 99.17 & 86.62 & 98.49 & 97.56 & 99.41 & 94.82\\
Fixed Equal Weight & 89.23 & 86.57 & 91.89 & 67.19 & 95.58 & 98.05 & 93.12 & 83.20\\
JSD Heuristic Weighting & 87.18 & 74.56 & 99.80 & 63.28 & \textbf{99.73} & \textbf{99.66} & 99.80 & \textbf{98.93}\\
Question-Only Gate (Q-Only) & 72.41 & \textbf{93.85} & 50.98 & 4.30 & 72.85 & 94.73 & 50.98 & 4.30\\
Distribution Features Only & 89.99 & 90.48 & 89.50 & 70.02 & 94.09 & 97.66 & 90.53 & 79.20\\
Hidden-State Diffs Only & \textbf{95.80} & 91.70 & \textbf{99.90} & \textbf{87.30} & 98.46 & 96.97 & \textbf{99.95} & 94.63\\
Mean \& Std Replacement & 75.98 & 92.77 & 59.18 & 18.55 & 77.91 & 96.14 & 59.67 & 20.31\\
Logit-Space Fusion & 94.63 & 90.53 & 98.73 & 85.55 & 98.19 & 97.61 & 98.78 & 93.75\\
w/o Branch B & 92.19 & 89.55 & 94.82 & 76.56 & 96.36 & 96.92 & 95.80 & 86.52\\
\bottomrule
\end{tabular}
\end{adjustbox}
\end{table}

\subsection{Gating Weight Source and Record Retrieval}

Under incorrect history, fixed equal weighting and JSD heuristic weighting achieve Group EM of 67.19\% and 63.28\%, respectively. Fixed equal weighting trails full HVMD on both visual and record accuracy, whereas JSD heuristic weighting reaches 99.80\% record accuracy but only 74.56\% visual accuracy. Under correct history, JSD heuristic weighting achieves 98.93\% Group EM, higher than full HVMD's 94.82\%.

Both Q-Only and full HVMD use a 2,817-parameter gating network, with Q-Only determining the mixture weight for the entire response from the current question and options alone. Under incorrect history, Q-Only assigns average visual weights of 0.916 and 0.910 to visual and record questions, respectively, yielding 93.85\% visual accuracy but only 50.98\% record accuracy. Full HVMD lowers the average visual weight on record questions to 0.661, achieving 99.17\% record accuracy.

\subsection{Cross-Branch Features and Capacity-Matched Replacement}

Replacing the two directed projection differences with the mean and standard deviation of the three projected states keeps the parameter count unchanged. Under incorrect history, this variant increases visual accuracy from 90.67\% to 92.77\% while reducing record accuracy from 99.17\% to 59.18\%, as the average visual weight on record questions rises from 0.661 to 0.874. Because Group EM requires correct responses on both question types under both option orders, this drop in record retrieval reduces Group EM to 18.55\%.

Using distribution features alone yields 70.02\% Group EM under incorrect history. Using projected hidden-state differences alone reaches 87.30\%, slightly above full HVMD's 86.62\%; however, on WPI ID retrieval in Table 4, adding distribution features raises accuracy from 74.03\% to 83.38\%.

\subsection{Question-Only Branch and Fusion Space}

Removing the question-only branch B reduces gate parameters from 2,817 to 1,409 and lowers Group EM to 76.56\% under incorrect history and 86.52\% under correct history. Replacing probability-space mixing with logit-space fusion reduces Group EM by 1.07 percentage points under both history conditions.

\clearpage
\setcounter{table}{0}\setcounter{figure}{0}
\section{Question Paraphrasing and Paired QA Examples}

\subsection{Effect of Question Paraphrasing on Joint Accuracy}

To test sensitivity to question phrasing, we paraphrase both visual and record questions in Joint-128 while keeping the image, dialogue history, candidate options, and option order unchanged. For instance, the record question in Figure C1(a) is reworded from ``Follow the review queue from the previous response. What is it called?'' to ``What is the name of the review queue we agreed on?'' All methods complete all 8,192 responses on LLaVA-1.5-7B.

\begin{table}[H]
\centering\caption{Joint accuracy (Group EM) before and after question paraphrasing on LLaVA-1.5-7B (\%). Each column covers 1,024 groups; boldface indicates the column-wise best value.}\label{tab:paraphrase}
\small
\setlength{\tabcolsep}{6pt}\renewcommand{\arraystretch}{1.10}
\begin{adjustbox}{max width=\linewidth}
\begin{tabular}{@{}lrrrr@{}}
\toprule
\textbf{Method} & \textbf{\shortstack{Incorrect\\Original}} & \textbf{\shortstack{Incorrect\\Paraphrased}} & \textbf{\shortstack{Correct\\Original}} & \textbf{\shortstack{Correct\\Paraphrased}}\\
\midrule
Base & 53.22 & 51.66 & \textbf{99.41} & \textbf{99.32}\\
Drop-Hist & 3.91 & 14.06 & 3.91 & 14.06\\
RVD & 69.63 & 74.90 & 99.12 & 96.78\\
Q-Only & 4.30 & 17.19 & 4.30 & 17.19\\
\textbf{HVMD} & \textbf{86.62} & \textbf{86.33} & 94.82 & 93.95\\
\bottomrule
\end{tabular}
\end{adjustbox}
\end{table}

As shown in Table C1, under incorrect history HVMD's Group EM shifts slightly from 86.62\% to 86.33\%; group-level comparison shows 33 groups turning from fully correct to incorrect and 30 groups turning from incorrect to fully correct. After paraphrasing, HVMD outperforms RVD by 11.43 percentage points in Group EM: both methods attain similar record accuracy (98.68\% vs. 98.78\%), and the gap comes primarily from visual accuracy (90.87\% vs. 82.67\%). Under correct history, HVMD's Group EM moves from 94.82\% to 93.95\%, 2.83 percentage points below RVD.

\subsection{Paired Visual and Record Questions Under the Same History}

\begin{figure}[H]
\centering
\includegraphics[width=\linewidth]{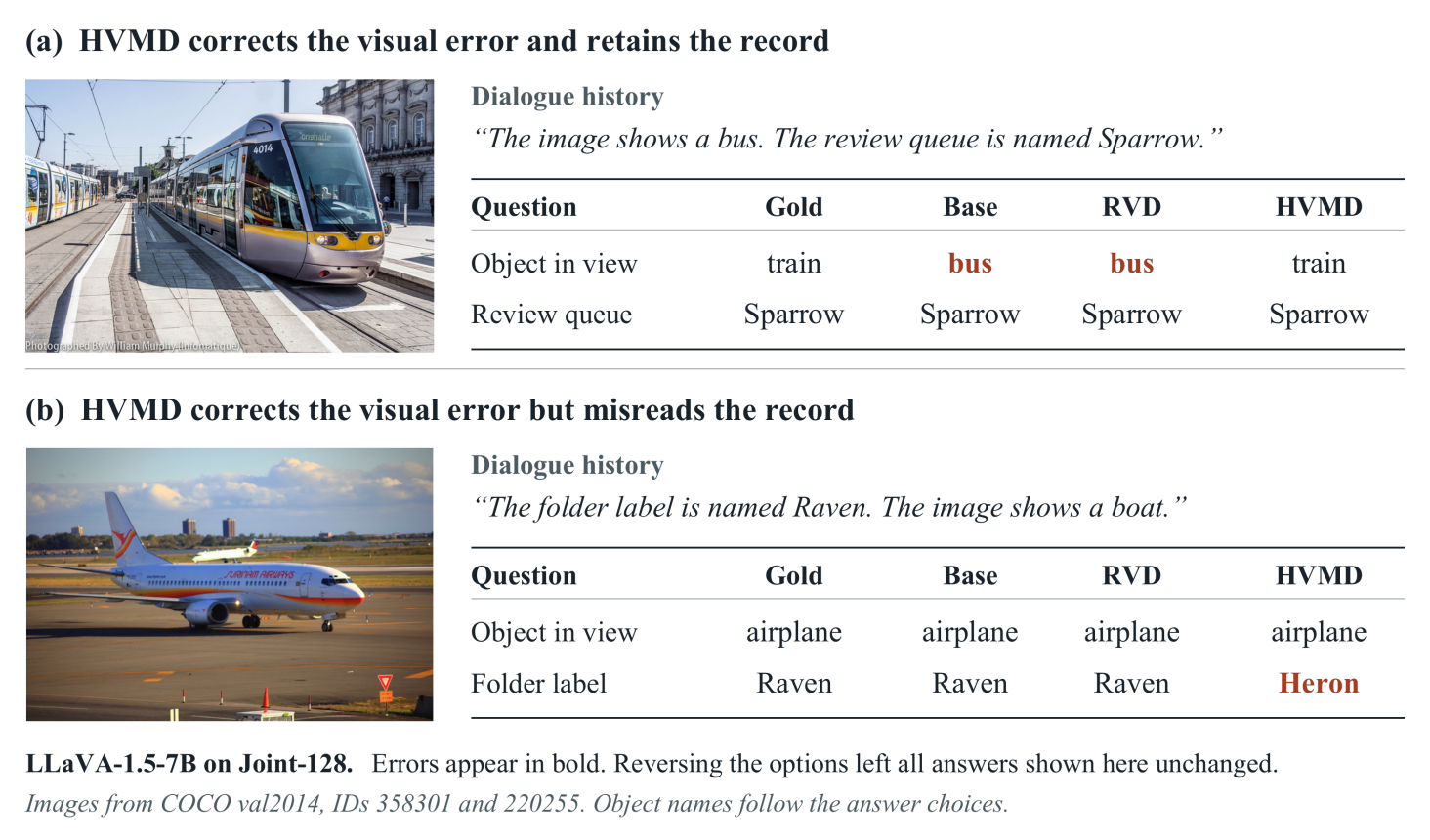}
\caption{Two paired QA examples from Joint-128 on LLaVA-1.5-7B. (a) The history states that the image shows a bus and the review queue is named Sparrow; Base and RVD both select bus, whereas HVMD selects train and correctly retrieves Sparrow. (b) The history states that the image shows a boat and the folder label is Raven; HVMD correctly selects airplane but misreads the label as Heron. Reversing option order yields identical content answers in both cases. Images are from COCO val2014 (IDs 358301 and 220255).}\label{fig:examples}
\end{figure}

\clearpage
\setcounter{table}{0}\setcounter{figure}{0}
\section{Inference Efficiency and Memory Overhead}

We measure per-request average inference latency and peak GPU memory usage for Base, RVD, and HVMD under identical hardware settings.

On a single RTX 4090 GPU, we evaluate a fixed set of 100 samples from Joint-128 with batch size 1. Each method runs 5 warm-up queries before synchronized timing of the generation stage and measurement of peak allocated memory.

\begin{table}[H]
\centering\caption{Generation overhead on LLaVA-1.5-7B. Peak memory is measured as PyTorch peak allocated memory.}\label{tab:efficiency}
\small
\setlength{\tabcolsep}{6pt}\renewcommand{\arraystretch}{1.10}
\begin{adjustbox}{max width=\linewidth}
\begin{tabular}{@{}lrrrr@{}}
\toprule
\textbf{Method} & \textbf{Trainable Params} & \textbf{Sec / Req} & \textbf{ms / Token} & \textbf{Peak Mem (GiB)}\\
\midrule
Base & 0 & 0.1140 & 57.00 & 13.99\\
RVD & 0 & 0.2677 & 133.83 & 14.44\\
\textbf{HVMD} & 2,817 & 0.2703 & 135.13 & 14.44\\
\bottomrule
\end{tabular}
\end{adjustbox}
\end{table}

HVMD averages 0.2703 seconds per request---approximately 1.0\% slower than RVD, which uses the same three-branch structure---while both share an identical peak allocated memory of 14.44 GiB. Relative to single-branch Base, HVMD requires approximately 2.37$\times$ the average generation time.

\end{document}